# Language models as blind estimators of real-world health data

Kevin Perez[1] [2]

[1] Institute of Oncology Research, Bellinzona, Switzerland
[2] Faculty of Biomedical Sciences, Università della Svizzera italiana, Lugano, Switzerland

Correspondence: Kevin Perez, kevin.perez@ior.usi.ch

## Abstract

**Background.** Large language models (LLMs) are increasingly asked for quantitative health facts, but most benchmarks test recall of published numbers. Whether models can estimate what real-world health data show when no one has published the figure, and whether they know how uncertain they are, is unknown.

**Methods.** We wrote 150 quantitative questions about three health datasets: the National Health and Nutrition Examination Survey (NHANES 2017–March 2020), MIMIC-IV v2.2 hospital records, and the All of Us Research Program (curated data repository C2025Q4R6). Each question was screened against the literature and reworded when a closely related figure had been published. Ground truth was computed from the data. For the credentialed datasets, scripts were run by a credentialed analyst inside each approved environment, and only aggregates were exported. Nineteen current model configurations from Anthropic, OpenAI and Google, and eight earlier models released between April 2025 and July 2026, were queried through their APIs without tools or data, three times per dataset. Each gave a point estimate and a 90% credible interval. The primary outcome was a scale-free error ratio: each answer's error relative to the typical error on the same question (1 = typical; lower is better). Secondary outcomes were the share of questions answered within 10% of the true value and the coverage of the 90% intervals.

**Results.** Claude Fable 5.2 made the smallest errors, 44% below the typical error at extra-high reasoning effort (error ratio 0.56, 95% CI 0.50–0.63) and 42% below at default effort (0.58, 0.52–0.66). GPT-6.2 astra at high effort (0.66), Gemini 4 neon (0.71) and Claude Opus 5.5 (0.73) followed. Small models made errors 16–50% larger than typical. The best configuration answered 49% of questions within 10% of the truth. Fable's 90% intervals contained the truth 89–91% of the time without being wider than other flagships' intervals, giving the best interval score; small models' intervals did so 39–63% of the time. More reasoning effort reduced errors by at most 14% and did not help Opus 5.5, at up to 5.3 times the cost. Errors fell steadily with release date, from an error ratio of 1.69 for GPT-4.1 (April 2025) to 0.56 for Fable 5.2 (November 2026). The share within 10% for a single configuration varied by up to 16 points between repeats on one dataset.

**Conclusions.** Frontier LLMs can estimate unpublished figures from real-world health data within 10% for up to half of questions, and the best are well calibrated. Most errors are systematic and shared across vendors. This capability has improved quickly since 2025, and benchmarks built on unpublished figures from cohort data offer a way to keep tracking it; single runs are too noisy to rank models a few points apart.

# Introduction

Clinicians, epidemiologists and health-system planners now ask LLMs for numbers: how common a condition is in a subgroup, how often a drug is prescribed, how a measurement differs between groups. A model that answers well can speed up study design, sample-size planning and sanity checks. A model that answers badly, and sounds sure, can mislead.

Existing medical benchmarks mostly test knowledge that is already written down: exam questions, guideline facts, or published prevalence figures [1, 2]. A strong score on them can reflect memorisation, and benchmark items may have leaked into training data. They also rarely ask for uncertainty, so they cannot tell a well-calibrated guess from a confident error.

We asked a different question: can a model estimate what real-world health data show, for a figure that has never been published, from its general knowledge of medicine and populations, and give an honest interval around it? Answering this needs questions whose true values exist only in the data. Real cohorts make that possible: we compute the answer, and the model cannot have seen it (Figure 1).

Recent work has begun to test this. LLMs predict the direction of neuroscience results better than experts [3] and the effects of unpublished social science experiments [4, 5], can forecast future events and experimental outcomes [6–9], can simulate survey samples [10], and can be asked for priors in Bayesian analyses [11–14]. Numeric estimates with stated uncertainty are usually overconfident: nominal 99% intervals for Fermi questions cover the answer about 65% of the time [15], and no model reached 90% coverage on quantitative forecasts of news events [16]. Closest to our work, OpenEstimate elicited priors for unpublished conditional means from NHANES 2017–2018 and two economic datasets, and found them inaccurate and overconfident, with little benefit from reasoning [17]. A second benchmark scored LLM knowledge of conditional distributions against survey microdata, including NHANES, BRFSS and MEPS [18].

No study we found has evaluated blind estimation against ground truth from credentialed, access-controlled clinical data, or compared current frontier models from Anthropic, OpenAI and Google on accuracy, interval calibration, cost, reasoning effort and run-to-run variation together. Credentialed data matter because their summary statistics are rarely on the open web, so they give the strongest guarantee that an answer was not memorised.

This study makes three contributions. First, it provides a benchmark of 150 unpublished figures from real-world health data across NHANES [19], MIMIC-IV [20] and All of Us [21], two of which are credentialed, covering proportions, means, medians, ratios and correlations; each figure was screened against the literature and reworded when a close figure existed. Second, it describes a privacy-preserving protocol for credentialed data, in which analysis scripts are written blind, run by a credentialed analyst inside the approved environment, and return only suppressed aggregates. Third, it evaluates 19 current configurations from three vendors and eight earlier models released since April 2025, each run three times through their APIs, measuring accuracy, calibration, the effect of reasoning effort, cost and run-to-run variation.

# Results

## Accuracy and calibration

We compared the answers of each model to 150 questions with true values computed from NHANES, MIMIC-IV and All of Us (Figure 1; Methods). The primary measure is the error ratio: each answer's error relative to the typical error of the 19 current configurations on the same question (1 = typical; lower is better). Claude Fable 5.2 made the smallest errors (Figure 2; pooled over datasets in Supplementary Figure S1; all values in Supplementary Data 1). At extra-high effort its errors were 44% below the typical error (error ratio 0.56, 95% CI 0.50–0.63), and at default effort 42% below (0.58, 0.52–0.66). GPT-6.2 astra at high effort followed (0.66, 0.58–0.75), then Gemini 4 neon (0.71, 0.63–0.81) and Opus 5.5 at its default medium effort (0.73, 0.65–0.83). Small models from every vendor made errors larger than typical: Gemini 3.8 Flash 1.16, Sonnet 5.5 1.28, GPT-6 luna 1.37 and Haiku 5.5 1.50. Rankings were consistent across datasets (Spearman rank correlation 0.80–0.90 between pairs of datasets), and Fable 5.2 had the lowest error ratio on all three.

On the secondary measures, Fable 5.2 at extra-high effort answered 48.9% of questions within 10% of the truth, GPT-6.2 astra at high effort 42.4%, Opus 5.5 41.3% and Gemini 4 neon 38.7%; small models answered 20–29%. The two accuracy measures ranked configurations almost identically (Spearman 0.95); Gemini 4 neon ranked fourth on the error ratio but sixth within 10%, because the error ratio also credits answers that are close but just outside 10%. Calibration separated the models more than accuracy did. Fable 5.2 and GPT-6.2 astra placed the truth inside their 90% intervals 89–91% of the time (95% CIs 85–94% and 86–95% for Fable 5.2 at extra-high and default effort), as a calibrated model should. Fable 5.2 did not achieve this by giving wider intervals. Relative to the typical error on each question, the median width of its intervals was 3.8–4.1, within the range of the other current flagship configurations (3.6–4.8). GPT-6.2 astra reached the same coverage with somewhat wider intervals (4.5–4.7). On the interval score, which rewards narrow intervals and penalises misses, Fable 5.2 was the best configuration (0.87 at extra-high effort and 0.91 at default, relative to the typical score), while GPT-6.2 astra at high effort was close to typical (0.98; Supplementary Data 1). Opus 5.5 and the Gemini 4 models were somewhat overconfident (79–87%), and small models were badly overconfident: 39% for GPT-6 luna, 51% for Sonnet 5.5, 54% for Gemini 3.8 Flash and 63% for Haiku 5.5. Their intervals were not always narrower than the flagships' (Haiku 5.5's median width was 4.7), but they were centred on larger errors, and their interval scores were 1.6–2.2 times the typical score.

## Reasoning effort, cost and model generation

More reasoning effort helped little (Figure 3a). Raising Fable 5.2 from its default to extra-high effort lowered its error ratio from 0.58 to 0.56 at 2.4 times the cost. Raising GPT-6.2 astra from no reasoning to high effort lowered it from 0.77 to 0.66 (14% smaller errors) at 4.2 times the cost, and high thinking on Gemini 4 argon lowered it from 0.84 to 0.75 at 5.3 times the cost. For Opus 5.5, the default medium effort was best (0.73); high and extra-high effort gave 0.76–0.77 and low effort 0.86. The lowest error available at each price came from GPT-6 luna below $0.0001 per question, then GPT-6.2 sol and Gemini 4 argon around $0.0005, GPT-6.2 astra and Opus 5.5 around $0.0015, and Fable 5.2 above $0.005. Opus 5.5 at medium effort cost 12% as much as Fable 5.2 at extra-high effort, with errors 30% larger.

Model generation mattered far more. Earlier models made larger errors, and errors fell steadily with release date (Figure 3b and Supplementary Data 1; Spearman −0.79 between release date and best error ratio across 15 flagship-tier models). GPT-4.1, released in April 2025, had an error ratio of 1.69 and GPT-5 (August 2025) 1.31. Claude Opus 4.6 and Gemini 3.1 Pro, both from February 2026, scored 1.26 and 1.28. The best models of mid-2026, GPT-5.5 (1.02) and Claude Opus 5 (1.00), matched the typical error of the current panel, and the best current configurations were 27–44% below it. Progress was not uniform within a vendor: Opus 4.8 (1.32) was no better than Opus 4.6. Earlier models were also less well calibrated, with 90% intervals that contained the truth 33–76% of the time; they answered 22–32% of questions within 10% of the truth, and their interval scores were 1.4–2.8 times the typical score.

## Where models stumble

Errors were mostly shared across vendors (Figure 4). In the heatmap, a row of one colour marks a question where nearly every model erred in the same direction. Five NHANES questions, one MIMIC-IV question and five All of Us questions were never answered within 10% by any run. The easiest items were those with a narrow natural range, such as ratios near 1 or the share of deaths that were female, where a 10% margin is generous (Table 1). Figure 5 shows the 12 questions where the truth most often fell outside the models' 90% intervals. They fall into four groups.

First, psychiatric diagnoses are more common in records than models expect. In All of Us, 76% of participants with an autism code also had an anxiety code, and 55% of those with a post-COVID condition code had a depression code; median predictions were 28–30% too low. Medicaid covered 38% of psychiatric admissions in MIMIC-IV, and models predicted 43% less. Second, standard treatments are used more often than models expect. Oral vancomycin was prescribed in 78% of *C. difficile* admissions and rifaximin in 77% of hepatic encephalopathy admissions, and models predicted 28% less for both. In NHANES, 61% of women aged 80 and over reported a metal implant, and models predicted 30% less.

Third, hospital practice differs from textbook expectations. Only 4.1% of asthma admissions aged 18–49 had an intravenous methylprednisolone prescription, while the median prediction was three times higher, although Fable 5.2 at extra-high effort came close (5.0%). A definition audit showed that the figure is robust to drug names, routes and ICD version, but that asthma was the principal diagnosis in only 5% of these admissions; when it was, 18.5% received intravenous methylprednisolone. Models therefore appear to have pictured admissions for an asthma attack rather than any admission with an asthma code. Similarly, 37% of observation stays lasted more than 48 hours, more than twice what models predicted. Fourth, associations are weaker than models expect. Only 26% of adults with uric acid of 9 mg/dL or more reported arthritis, and 12% of older adults with sleep trouble slept under 6 hours; models overestimated them by 55% and 69%. The correlation between daily steps and BMI in women aged 50 and over was −0.03, against a median prediction of −0.25, and Fitbit users with a BMI of 35 or more walked a median of 4,600 steps a day, about 21% fewer than predicted.

## Repeatability

Repeating the same configuration on the same prompt changed its share within 10%, averaged over datasets, by up to 6.7 points (Fable 5.2 default, 42.7–49.3%). On a single dataset, the spread reached 16 points (Gemini 4 argon on NHANES, 36–52%). Many configurations in the middle of the ranking lie within each other's run ranges (Supplementary Data 1), so they cannot be ranked from one run.

## Discussion

The best current models can estimate unpublished figures from real-world health data within 10% for about half of questions, and the best of them know when they are unsure. Claude Fable 5.2 led on all three datasets and, with GPT-6.2 astra, was calibrated at the nominal 90% level. Its errors were about 44% below the typical error. Below it, flagship models from three vendors had similar error ratios (0.66–0.77), with overlapping confidence intervals. This capability has improved quickly: in 19 months, the error ratio of the best available model fell from 1.69 to 0.56, a threefold reduction in typical error, and each vendor's current flagships beat its earlier models. Because the reference errors are fixed, future models can be placed on the same scale, which makes the benchmark useful for tracking this capability as models change.

### What drives performance

The choice of model tier mattered far more than reasoning effort. Moving from a small to a flagship model roughly halved the error (error ratio 1.16–1.50 against 0.56–0.73), while extra reasoning reduced errors by at most 14% and, for Opus 5.5, increased them. This suggests these estimates rest on stored knowledge of base rates and effect sizes rather than on step-by-step derivation. A model cannot reason its way to a prevalence it never learned.

The shared errors point to specific gaps (Figure 5). Models expected associations to be stronger than they are (uric acid and arthritis, steps and BMI), expected standard treatments to be used less than they are (oral vancomycin, rifaximin), and expected less psychiatric comorbidity in EHRs than is coded (anxiety in autism, depression after COVID-19). These look like priors drawn from clinical trials, textbooks and small studies that do not hold in routine records, national surveys or wearable data. They are also exactly the questions where an investigator might turn to a model for a quick number, which makes them the most useful targets for improvement. Because nearly every vendor made the same errors, they may reflect what the published literature says rather than how these populations look.

### Calibration and comparison with prior work

For a researcher using a model to plan a study, a correct interval is often more useful than a correct point estimate. Small models were the most dangerous in this respect: their 90% intervals missed the truth half the time or more, while flagship models from all three vendors were close to calibrated. Users who rely on small, cheap models for quantitative health facts should treat their stated certainty with suspicion. Our results agree with earlier work that reasoning effort adds little to blind estimation [17] and that small models are overconfident [15, 16]. They differ on calibration of the strongest models: OpenEstimate and QuantSightBench found frontier models' intervals too narrow [16, 17], whereas Fable 5.2 and GPT-6.2 astra here covered the truth about 90% of the time, Fable 5.2 with intervals no wider than those of less well calibrated models. Newer models, a simpler elicitation (a 90% interval rather than a parametric prior) and health questions closer to medical training data may each explain the difference. Our MIMIC-IV and All of Us questions add data that are not on the open web, and on them the ranking of models was the same as on public NHANES data.

### Limitations

This study has several limitations. Novelty is not proven: a short literature screen cannot rule out that a figure, or one close to it, is published somewhere or appears on the web. Our NHANES cycle overlaps the 2017–2018 data used by OpenEstimate [17], although none of our 50 NHANES questions matches any of its 74 released statistics, and the 11 that share a variable (such as blood mercury or waist circumference) use it in a different role or subgroup (Supplement). The 10% threshold is also uneven, being lenient for quantities with a narrow range, such as a waist-to-hip ratio near 1, and impossible for quantities near zero; no run came within 10% of a correlation of 0.03. The scale-free error ratio avoids both problems and ranked models almost identically (Spearman 0.95), so our conclusions do not depend on the threshold.

The sample is small, and 150 questions with three runs per configuration cannot separate models a few points apart. All models were queried in November 2026, and vendors update models behind the same names, so earlier models were measured as they are served now, which may differ from how they behaved at release; they were also run only at their default settings. Only 90% intervals were elicited, so calibration at other confidence levels was not tested. There is also no human baseline: clinicians and epidemiologists did not answer the same questions, so the study cannot say whether models outperform experts. Many questions would, however, be very difficult for a clinician to answer offhand, such as the exact rate at which two ICD codes co-occur in a specific subgroup of one cohort. Questions were drafted with LLM assistance, which may favour some models' framing, although ground truth was computed independently of any model. Finally, three US datasets do not represent all health systems, and MIMIC-IV covers a single hospital.

## Conclusion

Frontier LLMs can estimate never-published figures from real-world health data with useful accuracy for about half of questions, and the best are honest about their uncertainty. The gaps are systematic and shared across vendors. This capability has improved steadily since 2025, and unpublished figures from cohort data offer a way to keep measuring it.

# Methods

## Datasets

NHANES 2017–March 2020 (pre-pandemic P files) samples the US civilian non-institutionalised population; estimates are per person and survey-weighted, and questions drew on 38 interview, examination, laboratory and dietary files, which are public. MIMIC-IV v2.2 (hosp module) covers adult admissions to Beth Israel Deaconess Medical Center from 2008 to 2019; the unit is the admission unless a question states otherwise, and questions used the admissions, patients, diagnoses_icd and prescriptions tables, which require credentialed access through PhysioNet. The All of Us curated data repository C2025Q4R6 is a US volunteer cohort of 747,029 participants, 481,919 of them with EHR data; the unit is the participant, and questions used EHR diagnoses and drugs, surveys, physical measurements and Fitbit data, accessed in the Controlled Tier of the Researcher Workbench.

## Question design

Each dataset has 50 questions, each asking for one number: a percentage, mean, median, ratio, difference or correlation in a defined subgroup. Questions deliberately cross parts of the data that are rarely analysed together, such as sleep and work schedule in NHANES, discharge against medical advice and readmission in MIMIC-IV, or Fitbit sleep and depression codes in All of Us. Every question states its unit and its exact definitions, including ICD-9-CM and ICD-10-CM code ranges and drug ingredients.

**Table 1. Example questions.** Two questions per dataset, worded exactly as sent to the models: one that models answered well and one that they missed. Truth is the estimate from the data with its 95% CI. The model column shows Fable 5.2 at extra-high effort (first run) with its 90% interval.

| Question | Truth (95% CI) | Fable 5.2 xhigh (90% interval) |
| --- | ---: | ---: |
| *NHANES 2017–March 2020* | | |
| Among US women aged 20-49, what is the ratio of geometric mean blood selenium in those with serum ferritin < 15 ng/mL to those with ferritin >= 15 ng/mL? | 0.949 (0.928–0.970) | 0.980 (0.955–1.005) |
| Among US adults with serum uric acid >= 9.0 mg/dL, what percentage have ever been told by a doctor they have arthritis? | 26.4% (15.7–37.1) | 38% (26–51) |
| *MIMIC-IV v2.2* | | |
| Among admissions ending in in-hospital death, what percentage are female patients? | 45.8% (44.9–46.7) | 45.5% (43.0–48.0) |
| Among admissions ending in discharge against medical advice, what percentage are followed by another admission of the same patient within 30 days of discharge? | 34.5% (32.0–37.1) | 27% (19–36) |
| *All of Us C2025Q4R6* | | |
| Among male participants aged 40-60 with a type 2 diabetes code and program waist and hip measurements, what is the mean waist-to-hip ratio? | 0.991 (0.990–0.993) | 1.000 (0.980–1.025) |
| Among participants with Fitbit data, what percentage have a mean daily step count of 10,000 or more? | 14.8% (14.5–15.1) | 18% (12–25) |

## Novelty screen

Each question was checked with two to three literature searches (PubMed, Google Scholar-style queries, dataset publication lists and, for All of Us, the public Data Browser). Questions with the same statistic already published were replaced. Questions with a closely related figure (another cycle, subgroup or definition) were reworded. This affected 27 of 50 NHANES questions, 6 of 50 MIMIC-IV questions and 38 of 50 All of Us questions (35 in a first screen, 3 drug-uptake questions in a second). We also compared the NHANES questions with the 74 statistics released by OpenEstimate [17], which used the overlapping 2017–2018 cycle; none matched. A short search cannot prove that no paper exists, so "novel" means only that none was found.

## Ground truth and privacy

**NHANES.** Estimates use the survey weights (WTMECPRP for examination or laboratory variables, WTINTPRP for interview-only, WTDRD1PP for dietary recall). Standard errors come from a stratified delete-one-PSU jackknife, with ratio CIs on the log scale.

**MIMIC-IV and All of Us.** The author, who holds credentialed PhysioNet access to MIMIC-IV and All of Us Controlled Tier access, wrote, ran and checked every ground-truth analysis, and was the only person to access row-level data or see results before export. No row-level data were sent to any LLM service. Analysis scripts were written from public documentation and tested on the open-access MIMIC-IV demo (ODbL) or on a metadata-only schema check, then run by the author locally (MIMIC-IV) or in the All of Us Researcher Workbench. Only estimates, standard errors, 95% CIs and group sizes were returned. Results were suppressed for MIMIC-IV groups under 20 patients or any count of 1–10, and for All of Us any count of 1–20, following each data use agreement. No All of Us result needed suppression. MIMIC-IV standard errors are clustered by patient; medians use a cluster bootstrap (MIMIC-IV) or order-statistic CIs (All of Us).

## Models and prompting

We queried 19 current configurations through each vendor's API in November 2026 (Supplementary Data 1): Anthropic Claude Fable 5.2, Opus 5.5, Sonnet 5.5 and Haiku 5.5; OpenAI GPT-6.2 astra and sol and GPT-6 luna; Google Gemini 4 argon, carbon, neon and hydrogen, and Gemini 3.8 Flash. These models were released between September and November 2026. Where a model offered reasoning-effort settings, we tested the default and one or more higher or lower levels. To show progress over time, we also queried eight earlier models at their default settings: Claude Opus 4.6, Opus 4.8 and Opus 5; OpenAI GPT-4.1, GPT-5 and GPT-5.5; and Google Gemini 3 Flash and Gemini 3.1 Pro. GPT-4o and Gemini 2.5 Pro were also tried, but GPT-4o declined almost every request and Gemini 2.5 Pro is no longer offered through the API. Model versions were recorded from each API response.

Every model received the same single prompt per dataset: a short description of the dataset and its definitions, then the 50 questions, asking for a JSON array with a point estimate and a 90% credible interval per question. No tools were enabled, so no model could search the web or run code. No system prompt, examples or data were given. Each configuration was run three times on each dataset. Failed calls (rate limits, timeouts) were retried; replies were kept only if they contained valid estimates for all 50 questions.

## Outcomes

The **primary outcome** is the **error ratio**, a scale-free measure of how far each answer is from the truth. The 150 questions mix percentages, means, ratios, differences and correlations, some of them near zero, so a single relative threshold treats them unequally. The error ratio instead compares each answer with the typical error on the same question. For each question, the reference error is the median absolute error $|\text{estimate} - \text{truth}|$ across all API runs of the 19 current configurations. Earlier models are scored against the same reference errors but do not enter them. A run's score is log2(its absolute error ÷ the reference error), floored at log2(0.05) for near-exact answers. A configuration's error ratio is 2 raised to its mean score over all runs and questions: 0.5 means half the typical error, 2 means twice. The reference errors are fixed, so new models can be scored on the same scale. 95% CIs come from 1,000 bootstrap resamples of questions.

**Secondary outcomes** are the share of questions whose point estimate lies within 10% of the true value ($|\text{estimate} - \text{truth}| \leq 0.1 \times |\text{truth}|$), an easy-to-read summary; the median relative error; the **coverage** of the 90% intervals (the share of questions whose truth falls inside the interval; a calibrated model scores about 90%); and the cost per question, computed from the token counts each API reported and each vendor's list price on 25 November 2026. Because a model can reach nominal coverage with very wide intervals, we also report how informative the intervals are: the median interval width relative to the question's reference error, and the interval score (Winkler score at $\alpha = 0.1$: the interval width plus 20 times the distance by which the truth falls outside the interval) [16, 22]. Like the error ratio, the interval score is expressed relative to the median score of the current configurations on each question,

as 2 raised to the mean log2 ratio. Coverage and interval scores have 95% CIs from 1,000 bootstrap resamples of questions.

Scores were computed per run, then averaged over the three runs per dataset, then over the three datasets. We report the range of the three run-level averages as a measure of run-to-run variation. With three runs per configuration we did not perform formal significance tests.

## Declarations

**Data availability.** NHANES data are public from the CDC. MIMIC-IV v2.2 is available to credentialed users through PhysioNet. All of Us data are available to registered researchers through the Researcher Workbench. All 150 questions, their true values with 95% CIs, and the reference errors are released with the code. All released values are aggregates that comply with each dataset's dissemination rules: no group under 20 patients and no count of 1–20 is reported. Released files carry a canary string, given in the repository, so that training-data contamination can be detected.

**Code availability.** The questions, ground-truth scripts (`nhanes_truth.py`, `mimic_truth.py`, `aou_truth.py`), the API runner (`run_api.py`) and scoring and plotting scripts are available at https://github.com/perez-kevin/blind-health-estimation. Each dataset has its own folder (nhanes/, mimic/, aou/) with its questions, true values, ground-truth script and raw model replies with token counts.

**Ethics.** NHANES data are publicly available and de-identified; the NHANES protocols were approved by the NCHS Research Ethics Review Board, and all participants provided written informed consent. MIMIC-IV v2.2 was accessed through PhysioNet under credentialed access and the PhysioNet Credentialed Health Data Use Agreement; the collection of patient information and creation of the research resource were reviewed by the Institutional Review Board at the Beth Israel Deaconess Medical Center, which granted a waiver of informed consent and approved the data sharing initiative [20]. All of Us data were accessed through the Researcher Workbench under the Controlled Tier, in accordance with the All of Us Data Use and Registration Agreement; per All of Us policy, the All of Us Institutional Review Board has determined that research using Controlled Tier data does not constitute human subjects research, so separate institutional review board approval is not required. No row-level MIMIC-IV or All of Us data were shared outside the approved environments or sent to any LLM service. No results specific to American Indian or Alaska Native populations were produced.

**Acknowledgements.** We thank the participants of NHANES, MIMIC-IV and the All of Us Research Program. The All of Us Research Program is supported by the National Institutes of Health, Office of the Director: Regional Medical Centers: 1 OT2 OD026549; 1 OT2 OD026554; 1 OT2 OD026557; 1 OT2 OD026556; 1 OT2 OD026550; 1 OT2 OD 026552; 1 OT2 OD026553; 1 OT2 OD026548; 1 OT2 OD026551; 1 OT2 OD026555; IAA #: AOD 16037; Federally Qualified Health Centers: HHSN 263201600085U; Data and Research Center: 5 U2C OD023196; Biobank: 1 U24 OD023121; The Participant Center: U24 OD023176; Participant Technology Systems Center: 1 U24 OD023163; Communications and Engagement: 3 OT2 OD023205; 3 OT2 OD023206; and Community Partners: 1 OT2 OD025277; 3 OT2 OD025315; 1 OT2 OD025337; 1 OT2 OD025276. In addition, the All of Us Research Program would not be possible without the partnership of its participants.

**Funding.** This research received no specific funding.

**Author contributions.** Kevin Perez conceived the study, wrote the questions, ran the ground-truth analyses and the model benchmark, analysed the results and wrote the manuscript.

**Competing interests.** The author declares no competing interests. One evaluated vendor, Anthropic, also produced the AI assistant used to draft questions and code.

**Use of AI tools.** An AI assistant (Claude) helped draft questions, analysis code and this manuscript. The assistant never had access to row-level data or to the credentialed environments: the author reviewed all analysis code, ran every ground-truth analysis, and checked all numbers against the output files.

## Figures

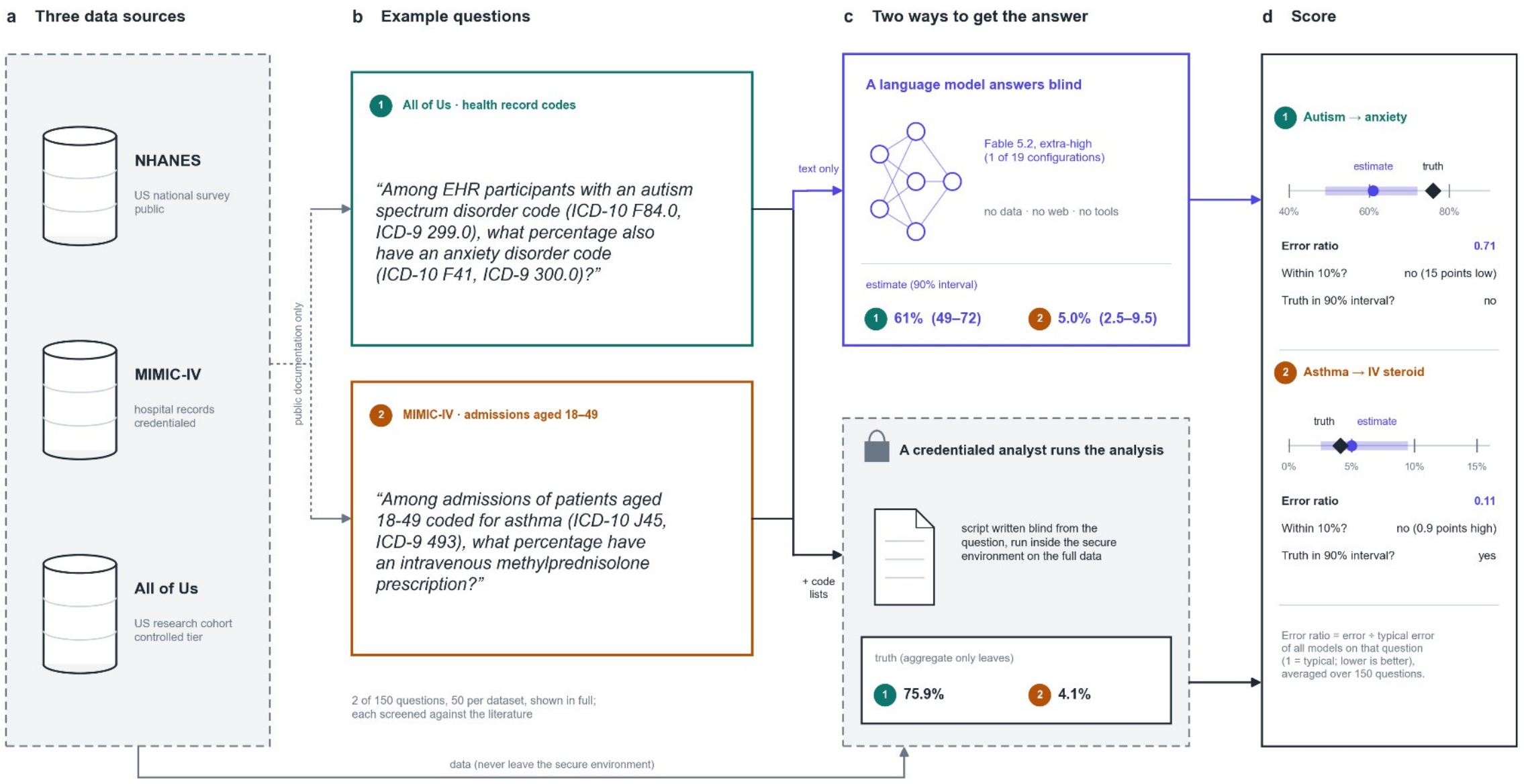

**Figure 1. How the benchmark works.** **a,** Three health datasets are the source: NHANES (public), MIMIC-IV (credentialed) and All of Us (controlled tier). **b,** From their public documentation only, we wrote 150 questions (50 per dataset), each asking for one number not found in the literature; two examples are shown, All of Us question A38 (1) and MIMIC-IV question M41 (2). **c,** Each answer is obtained in two ways that never share data. A language model receives only the question text, with no data, web access or tools, and returns a point estimate and a 90% interval (19 current configurations and eight earlier models from Anthropic, OpenAI and Google, three runs each; shown: Fable 5.2 at extra-high effort, first run). Separately, an analysis script written without seeing the data is run by the author, who holds approved access, inside the secure environment, and only an aggregate leaves. **d,** The estimate is compared with the truth and scored by the error ratio (primary), whether it is within 10% of the truth, whether the truth lies inside the 90% interval, cost and repeatability. In example 1 the model answered 61% (49–72%) against a truth of 75.9% (error ratio 0.71); in example 2 it answered 5.0% (2.5–9.5%) against 4.1% (error ratio 0.11), inside its interval but not within 10%.

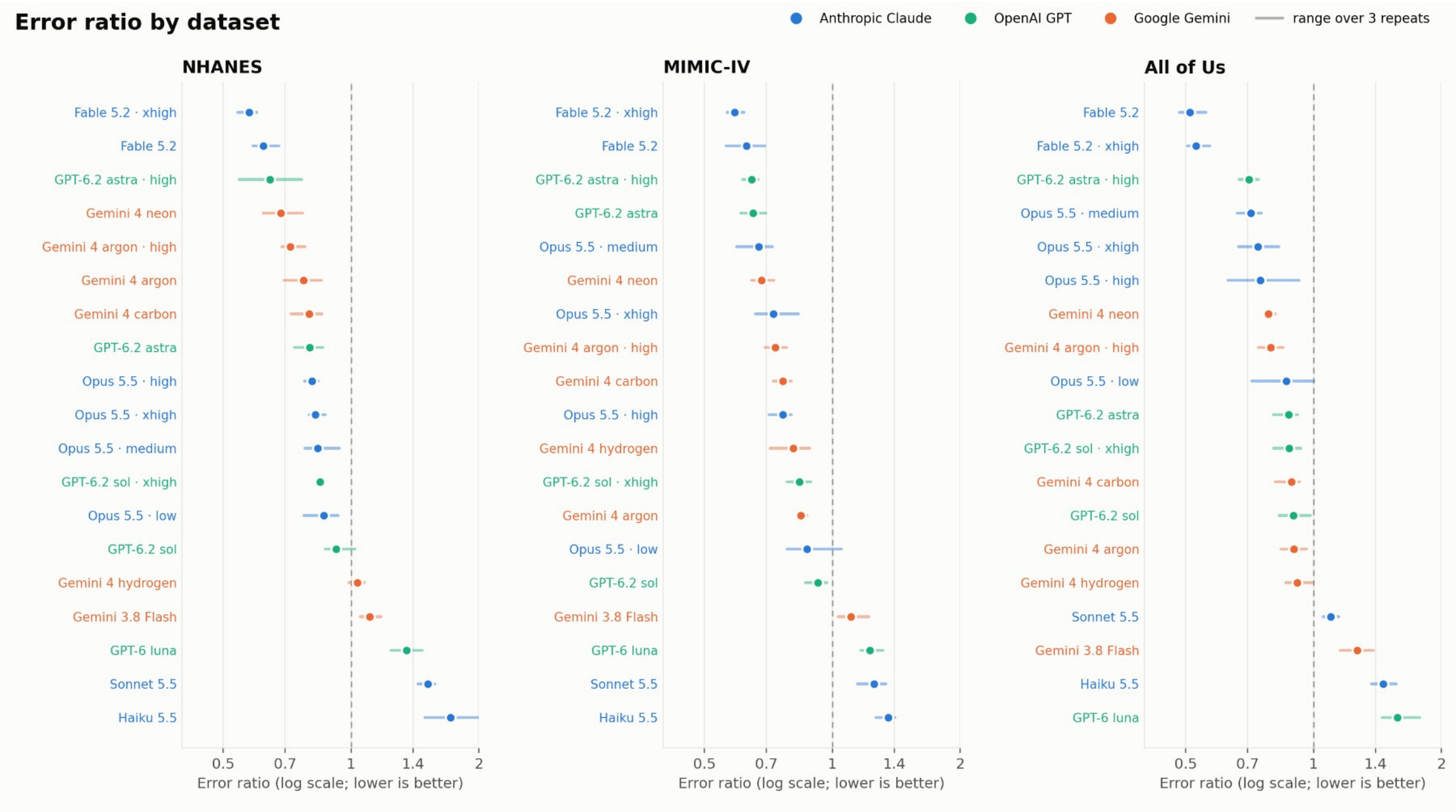

**Figure 2. Error ratio by dataset.** Error ratio on NHANES, MIMIC-IV and All of Us, with models ranked separately within each dataset; label colour shows the vendor. Dots show the error ratio over all three runs, lines the range across the three runs.

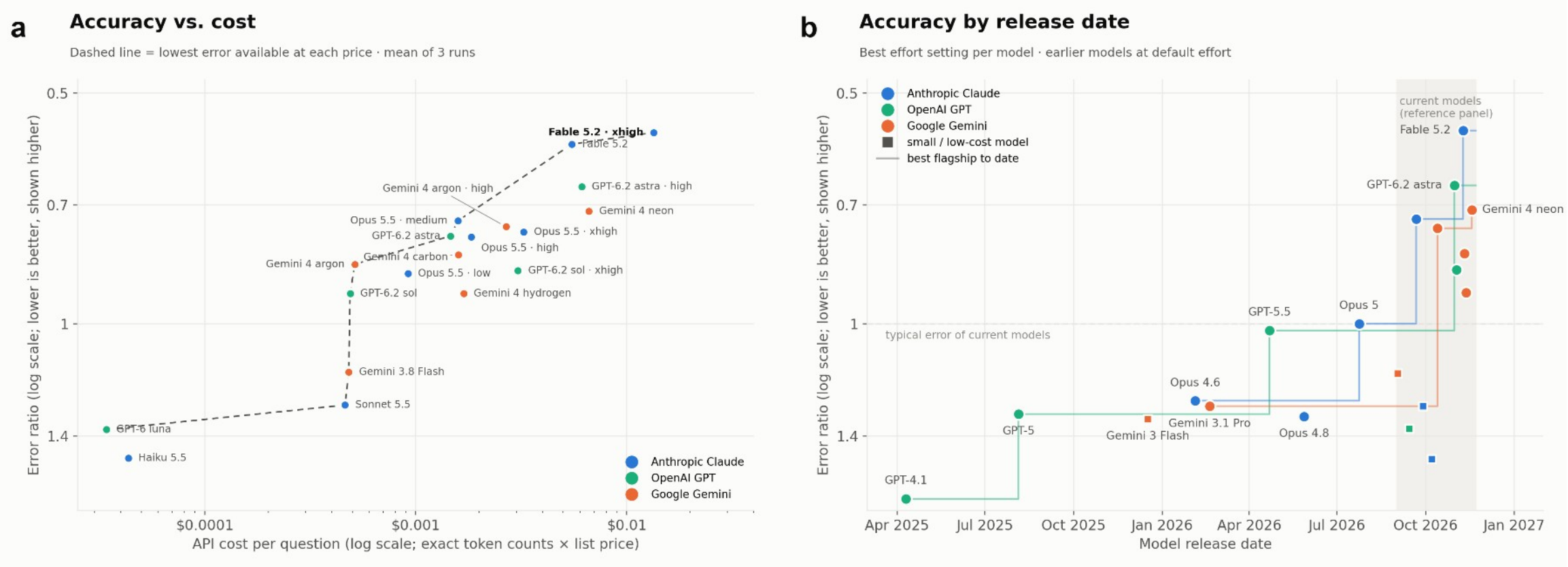

**Figure 3. Error ratio against cost and by release date. a,** Error ratio against API cost per question for the 19 current configurations (three runs on each dataset). Cost uses the token counts reported by each API and list prices on 25 November 2026. Both axes are on a log scale, and the dashed line joins the configurations with the lowest error available at each price. Earlier models are not shown, because their current prices do not reflect their prices at release. **b,** Error ratio by model release date, April 2025 to November 2026. Each marker is one model at its best reasoning-effort setting (earlier models at their default setting); squares mark small, low-cost models, and lines show each vendor's lowest flagship error ratio available to date. The shaded band marks the 19 current configurations that define the reference errors. Across 15 flagship-tier models, later release went with lower error (Spearman −0.79). Release dates are the creation dates reported by the Anthropic and OpenAI APIs and the first availability dates in the Gemini API changelog. In both panels the error axis is on a log scale and inverted so that better is higher.

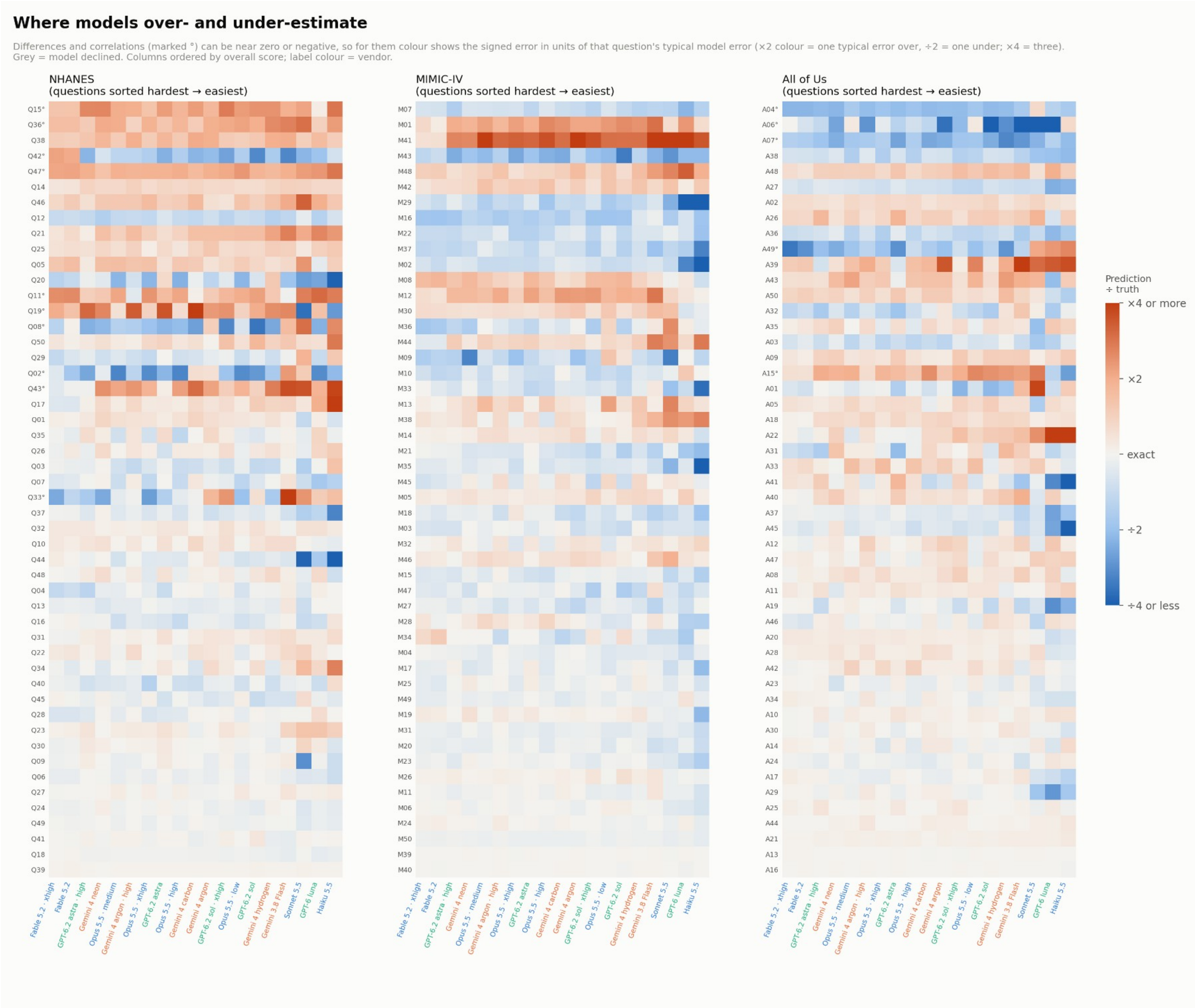

**Figure 4. Prediction relative to truth for every question and model.** For proportions, means, medians and ratios, each cell is the model's prediction divided by the true value (geometric mean over three runs), on a log scale: red = overestimate, blue = underestimate. Differences and correlations (15 questions, marked °) can be near zero or negative, so a ratio to the truth is not meaningful; for them the colour shows the signed error in units of that question's typical model error (the median absolute error across all runs), on the same colour scale, so that the ×2 shade means one typical error too high and the ×4 shade three. Questions are sorted from hardest (fewest runs within 10%) to easiest within each dataset; columns are ordered by overall score, labels coloured by vendor. Grey marks a model that declined.

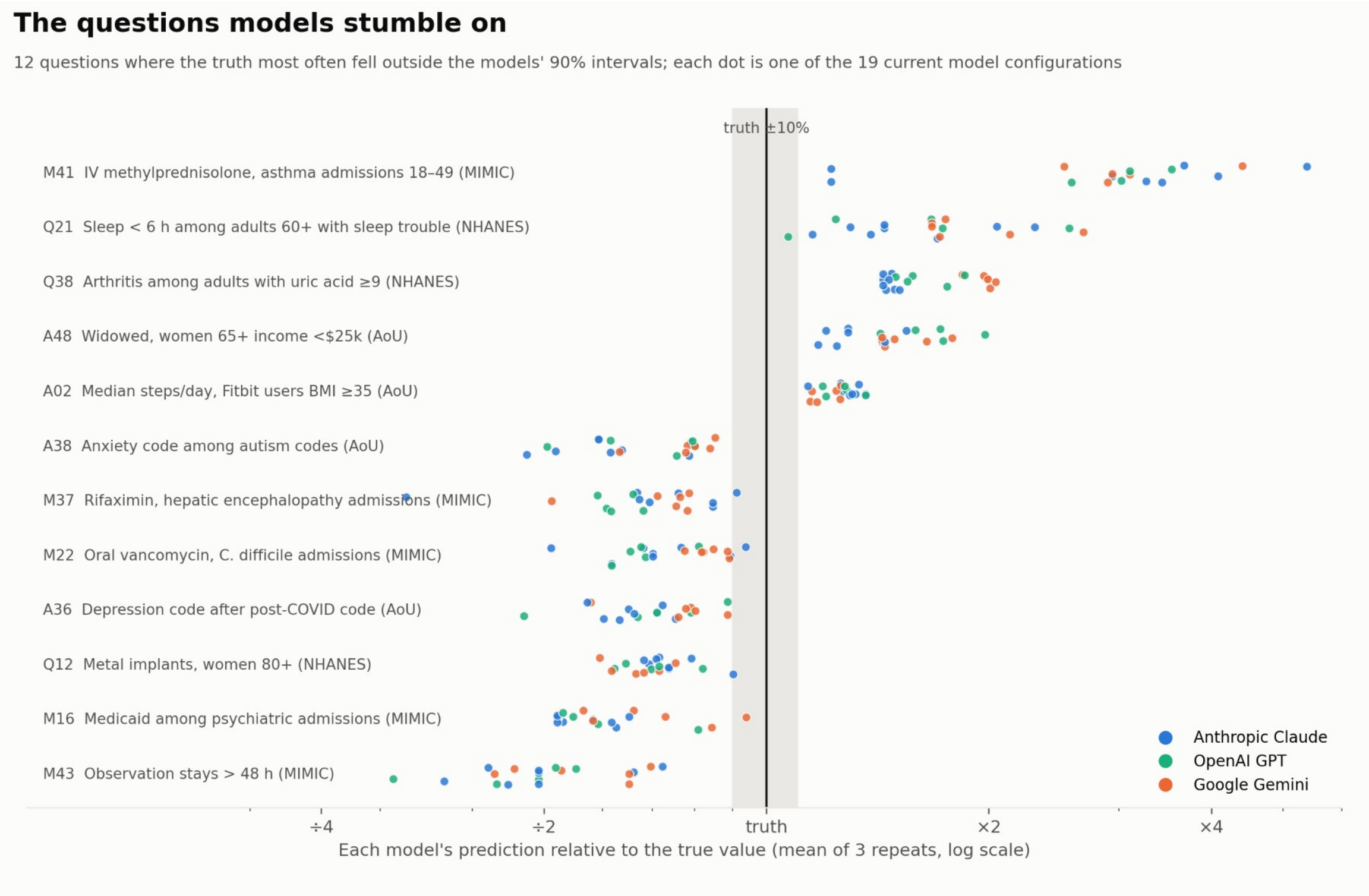

**Figure 5. The questions models stumble on.** The 12 questions with a positive true value where the truth most often fell outside the models' 90% intervals. Each dot is one of the 19 current model configurations (mean of three runs), placed by its prediction relative to the truth on a log scale. The grey band marks ±10% of the truth.

# Supplementary material

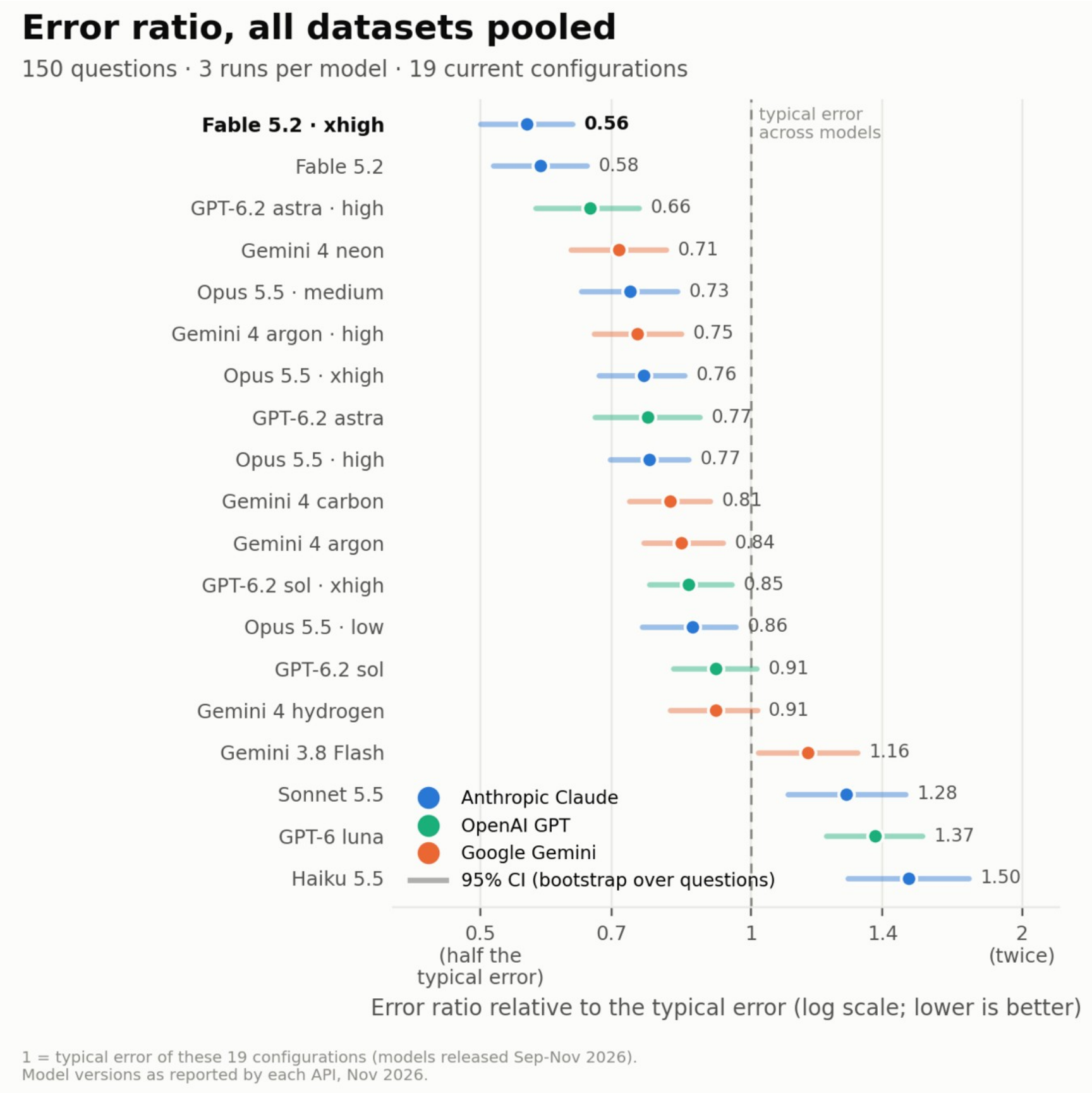

**Figure S1. Error ratio by model configuration.** Each configuration's error relative to the typical error on the same question, over all 150 questions and three runs (log scale; 1 = typical error across configurations, lower is better). Lines show 95% CIs from 1,000 bootstrap resamples of questions. Colours indicate the vendor. 1 = typical error of the 19 current configurations. Earlier models are shown in Figure 3b and Supplementary Data 1.

**Supplementary Data 1 (Excel file).** `Supplementary_Data_1.xlsx` has three sheets. *Model results*: one row per model configuration, current or earlier, with the error ratio and its 95% CI overall and by dataset, the share of questions within 10% of the truth by dataset and averaged with the range over runs, median relative error, 90% interval coverage with its 95% CI, median interval width, interval score ratio with its 95% CI, and cost per question. *Question difficulty: one row per question, with the share of runs within 10%, the share whose 90% interval contained the truth, and the median prediction relative to the truth; with question text and true value, computed over the 19 current configurations. README*: definitions. The file is available at https://github.com/perez-kevin/blind-health-estimation (paper/Supplementary_Data_1.xlsx).

**Overlap with OpenEstimate.** OpenEstimate released 74 NHANES 2017–2018 statistics: means of waist, weight, cholesterol and blood metals, and probabilities of self-reported diabetes, cancer, heart attack, depression medication, insulin use, insurance and difficulty concentrating, each conditioned on one to three of the same variables. None of our 50 NHANES questions asks the same statistic. Eleven share a variable in a different role or subgroup: Q13 (blood mercury by years in the US among foreign-born

Hispanic adults), Q04 (diagnosed diabetes, used to define an undiagnosed group), Q05, Q18, Q44 and Q45 (waist), Q06, Q26 and Q40 (weight), and Q33 and Q46 (depression, measured by PHQ-9 rather than medication). The full comparison is in `nhanes/openestimate_overlap.md`.